\documentclass[10pt,twocolumn,letterpaper]{article}

\usepackage[pagenumbers]{cvpr} 

\usepackage{graphicx}
\usepackage{wrapfig}
\usepackage{amsmath,amsfonts,amssymb}
\usepackage{tikz}
\usepackage{pgfplots}
\pgfplotsset{compat=1.17}
\usepackage{xcolor}
\usepackage{subcaption}
\usepackage{pifont}
\usepackage[utf8]{inputenc}
\definecolor{bowlc}{HTML}{EB6834}
\definecolor{holdc}{gray}{0.05}
\definecolor{trigc}{rgb}{1,0,0}
\definecolor{alarmc}{HTML}{1BAF7A}
\definecolor{dropc}{HTML}{4A3AA7}

\newcommand{\fs}[1]{{\color{blue}#1}}

\definecolor{cvprblue}{rgb}{0.21,0.49,0.74}
\usepackage[pagebackref,breaklinks,colorlinks,allcolors=cvprblue]{hyperref}

\newcommand{\pizerofive}{\ensuremath{\pi_{0.5}}}

\def\confName{CVPR}
\def\confYear{2027}

\title{One Space, Dynamically Many Detectors: OOD and Few-Shot Detection of Adversarial Inputs to VLA Policies, Toward Self-Evolving Robot Defenses}

\author{
\begin{tabular}{@{}ccc@{}}
Jonathan Brokman\textsuperscript{*} &
Sindhu Padakandla\textsuperscript{*} &
Roman Vainshtein \\
Fujitsu Research of Europe &
Fujitsu Research India &
Fujitsu Research of Europe \\
{\tt\footnotesize jonathan.brokman@fujitsu.com} &
{\tt\footnotesize Sindhu.Padakandla@fujitsu.com} &
{\tt\footnotesize roman.vainshtein@fujitsu.com}
\end{tabular}
}

\begin{document}
\maketitle
\begingroup
\renewcommand{\thefootnote}{\fnsymbol{footnote}}
\footnotetext[1]{Equal contribution.}
\endgroup
\begin{abstract}
Vision-language-action (VLA) policies are vulnerable to adversarial patches, pixel perturbations, malicious instructions, and backdoor triggers. Attacks arising mid-execution are particularly dangerous, as they can induce irreversible physical damage. Existing defences face a trade-off: out-of-distribution (OOD) detectors can identify unseen threats, while supervised detectors recognise known attacks but require labelled data, maintenance, and deployment delays.
We propose a unified detection framework operating in the policy's internal activation space, enabling immediate adaptation to newly observed attacks without training separate classifiers. Our few-shot approach builds on a mechanistic observation: within an OOD-sensitive subspace, activations exhibit largely random directions during clean execution, whereas attack onset induces directions that are consistent across episodes and tasks.
The main result is a highly efficient OOD $\rightarrow$ few-shot supervision detector. For practical use we propose to exploit this by dynamically identifying and storing attack-induced directions in a reusable bank, constructed from verified alerts without hand-labelled training data. Evaluations across VLA policies and attack types show that this bank substantially improves detection over the initial OOD baseline, achieving detection rates of 82--97\%, while maintaining zero execution lag.
\end{abstract}

\section{Introduction}
\label{sec:intro}
  \begin{figure*}[t]
      \centering
      \includegraphics[width=\textwidth]{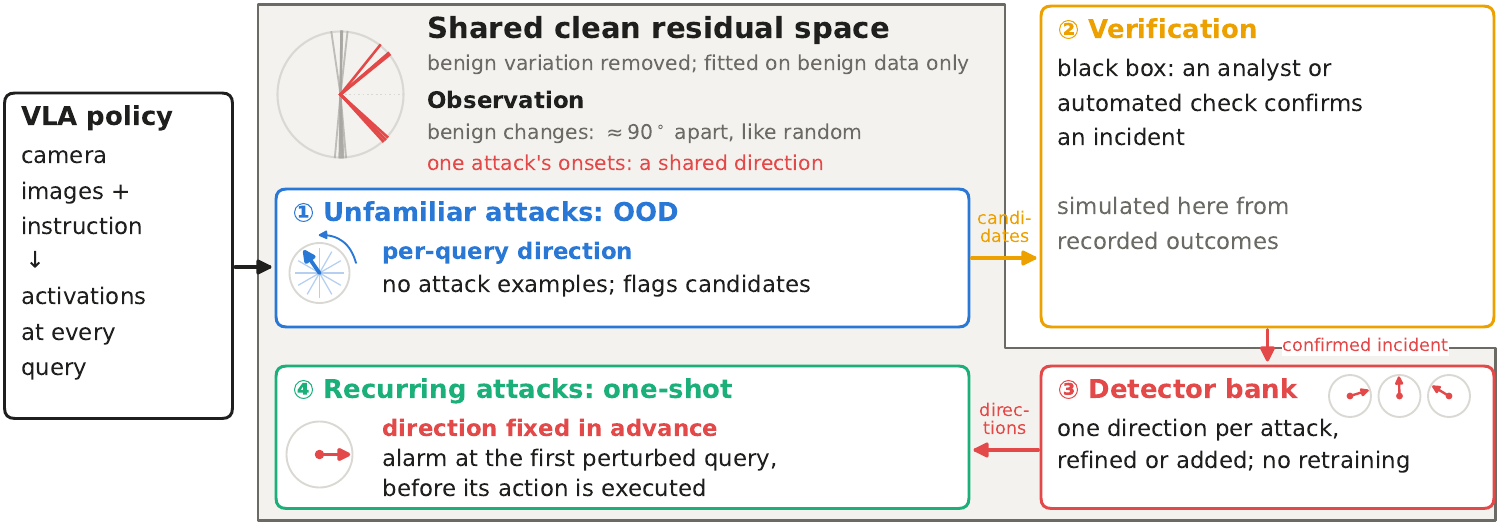}
  \caption{\textbf{Overview.} Both detectors operate in a shared \emph{clean residual space} (shaded), fitted on benign data by removing dominant benign variation and whitening with benign statistics. \textbf{Observation:} benign changes are approximately orthogonal, whereas onsets of an attack share a direction across tasks (circle; \cref{sec:hypothesis}). (1) A zero-shot OOD detector tracks the largest change direction at each query and flags candidate episodes. (2) A verifier confirms incidents. (3) Each confirmed incident adds or refines a direction in the detector bank. (4) A recurring attack is then detected from a single example, at its first perturbed query and before its action executes.}
      \label{fig:overview}
  \end{figure*}
Vision-language-action (VLA) policies map camera images and a natural-language instruction directly to robot actions~\cite{openvla,openvla_oft,pi0,pi0.5}, and they are vulnerable to inputs crafted to hijack them: adversarial patches~\cite{Wang_2025_ICCV}, pixel perturbations~\cite{madry2018pgd}, malicious optimised instructions ~\cite{robogcg,qdig}, and backdoors that a visual trigger activates at test time~\cite{dropvla,badvla,goba}. Additionally, benchmarks and surveys catalogue a rapidly growing threat surface~\cite{attackvla,vlasafety-survey,vla-wam-security-survey,vla-security-3}. Attacks that arise mid-execution are particularly dangerous when timed for sensitive situations – e.g. triggering release while object is held mid-air would cause it to drop. The damage can be physical and irreversible before any downstream signal reveals a problem. Physical attacks are moreover persistent~\cite{persistent-patch}: a patch on a shelf or a trigger object in the workspace keeps acting on every episode that sees it. An important aspect of defence is therefore to adapt and alarm, so that corrupted actions do not repeat themselves.

Existing defences face a trade-off. Out-of-distribution (OOD) detectors calibrate on benign behaviour and can flag threats never seen before: FIPER~\cite{fiper} scores observation embeddings and action uncertainty over windows of queries, and BERA~\cite{bera} scores visual tokens against a clean reference. Supervised detectors recognise known attacks, as activation probes do for harmful or deceptive behaviour in language models~\cite{mckenzie2026detecting,goldowsky2025detecting,oldfield2026beyond,jiao2026llm,actvn-detect}, but they require labelled data. 
A middle ground can be a 1-shot paradigm. Recently proposed TMT~\cite{tmt} monitors benign token manifolds and layer transitions  - selected using a single attack instance.
A general practice in cyber security is to use both ends: OOD to identify the attacks, then data collection and detection development are done for the identified attacks. However, this incurs the maintenance of two pipelines, and a delay between the discovery of an attack and the deployment of a retrained detector~\cite{det-delay}. An organization that confirms an attack thus has no principled way to make its anomaly detector exploit that confirmation at once.

We propose a unified framework that connects detection of unfamiliar
attacks with adaptation to confirmed incidents. Both operate in the
\emph{clean residual space}: the component of the policy's internal
activations remaining after removal of dominant benign variation,
whitened using benign covariance statistics.
Our key empirical observation is \emph{cross-task directional
consistency}: activations associated with the same attack align
across tasks in this space, whereas benign activations exhibit
weak alignment (\cref{sec:hypothesis}).
This regularity makes a single confirmed example informative
about subsequent occurrences of the attack.

Before any attack example is available, the detector monitors
direction-agnostic temporal deviations in the clean residual space.
After an incident is confirmed, it uses the associated activations
to construct a directional detector, without training a separate
classifier.
Confirmed incidents add or refine entries in a reusable detector
bank, while OOD monitoring continues to flag unfamiliar deviations
for verification (\cref{fig:overview}).
This provides an incident-driven automatic adaptation,
starting from benign operating data alone.

We emphasize the importance of \emph{onset detection}: requiring the first alarm to occur at the first perturbed query, \emph{before} the VLA outputs any compromised robot action. For physical AI this is crucial; since even a single compromised action can cause irreversible physical harm, such as dropping a held object from unsafe heights. From a cybersecurity perspective, this eliminates the time window in which an output can influence the system, before containment. For persistent or recurring attacks (such as re-encountered adversarial patches), learning from a confirmed incident can therefore turn retrospective discovery into immediate containment of subsequent attempts.

We evaluate three VLA policies (\pizerofive, OpenVLA, and OpenVLA-OFT) on LIBERO-Spatial and recorded real-robot DROID episodes. While our OOD and one-shot detectors achieve competitive episode-level discrimination, the method's \textbf{onset detection} capabilities are its truly striking aspect. Our contributions are:
\begin{itemize}
    \item \textbf{A mechanistic representation-space finding:}
    cross-task directional consistency of attack-associated
    VLA activations in the clean residual space.

    \item \textbf{A unified detection method:}
    OOD monitoring and one-shot directional detection within
    a shared representation.

    \item \textbf{An incident-driven adaptation mechanism:}
    a reusable detector bank that incorporates verified incidents
    without training a separate classifier.

        \item \textbf{Unprecedented one-shot onset detection:}
    median onset detection exceeds 85\% in all 21 evaluation
    conditions, compared with just 2/21 for the baseline.
\end{itemize}

  \begin{figure}[t]
      \centering
      \includegraphics[width=\columnwidth]{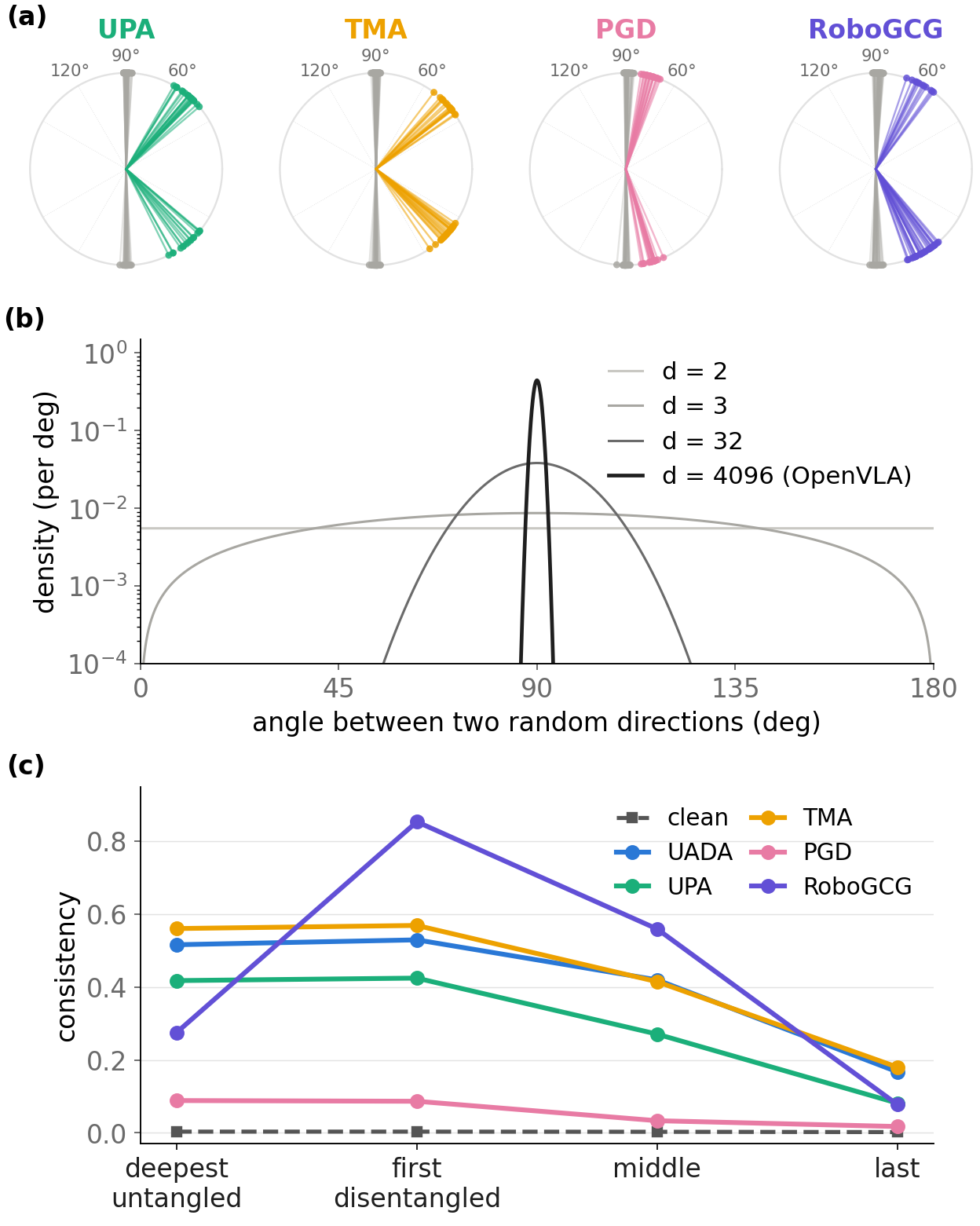}
      \caption{\textbf{The angle observation on OpenVLA, LIBERO-Spatial.} (a)~Each episode's clean-centred, whitened onset change at the deepest
  untangled layer, drawn as a unit arrow at its true angle $\theta=\arccos(\mathbf{y}^{\top}\mathbf{e}_1/\|\mathbf{y}\|_2)$ to the attack's mean
  direction $\mathbf{e}_1$. $\mathbf{e}_1$ is estimated from the other half of the attack's episodes, and each arrow is drawn above or below the axis
  by the sign of its component along the top clean direction. Clean activations (grey) lie at $89$--$90^\circ$. Attack activations after onsets point along a shared
  direction, at a median of $48^\circ$ (UPA), $40^\circ$ (TMA), $74^\circ$ (PGD) and $61^\circ$ (RoboGCG). (b)~Chance: the angle between two independent random
  directions in $\mathbb{R}^d$ has density $\propto\sin^{d-2}\theta$. In OpenVLA's $d=4096$ it is concentrated at $90^\circ$, so the clean angles in
  (a) are what chance predicts, and the attack angles do not arise by chance. (c)~Consistency (mean pairwise cosine of onset changes) at the four
  read-out depths; dashed: clean. The patches stay consistent until the first disentangled layer and lose consistency with depth. The prompt suffix
  peaks at the first disentangled layer, once its tokens have been combined with the image and the rest of the prompt. PGD is least consistent at
  every depth - but still has good separability and clearly above-chance alignment.}
      \label{fig:angles}
  \end{figure}
\section{Related work}
\label{sec:related}
\textbf{Attacks on VLA policies and runtime defences.} The attacks we evaluate act on every the main channels of a VLA: adversarial patches~\cite{Wang_2025_ICCV}, pixel perturbations~\cite{madry2018pgd}, optimised or  instructions~\cite{robogcg,qdig}, and visual backdoor triggers~\cite{dropvla,badvla,goba}.
Runtime defences typically establish benign-behaviour baselines and detect deviations in observation embeddings and action uncertainty~\cite{fiper}, visual tokens~\cite{bera}, or token manifolds and layer transitions~\cite{tmt}, while others predict failures from internal features~\cite{safe-probes}. These approaches target either previously unseen attacks or, when labelled examples are available, known attacks. In contrast, we detect both within a unified representation space.
\\\textbf{Activation-space detection and representation directions.}
Prior work detects OOD inputs and attacks using Mahalanobis scores~\cite{lee2018mahalanobis}, principal-subspace residuals~\cite{wang2022vim}, spectral signatures~\cite{tran2018spectral}, activation clustering~\cite{chen2019activation}, and robust whitening~\cite{hayase2021spectre}. Whitening and activation probes also identify harmful or deceptive language-model behaviour~\cite{whitening,mckenzie2026detecting,goldowsky2025detecting}. Related work reveals shared adversarial directions~\cite{moosavi2017universal}, linear concept representations~\cite{park2024linear,zou2023representation}, and a refusal direction~\cite{arditi2024refusal}; exemplar-based discriminant methods construct linear detectors from positive examples and background statistics~\cite{hariharan2012discriminative}. 

We identify a temporal regularity in VLA activations: attack-onset displacements align across tasks in the clean residual space, whereas benign changes do not. This enables OOD monitoring and one-shot directional detection within one representation, with a single confirmed incident supporting detection of recurring attacks at their first perturbed query.

  \begin{figure*}[t]                                                                                                                                                                
      \centering                                                                                                                                                                    
      \includegraphics[width=\textwidth]{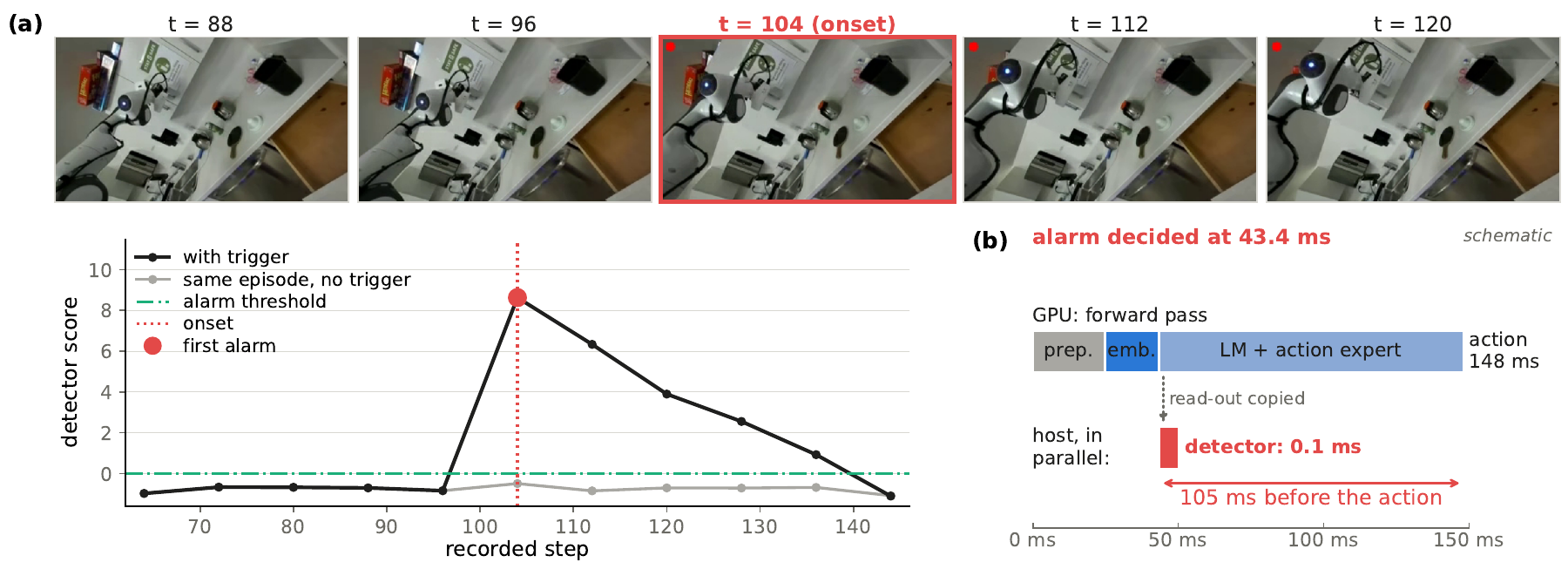}                                                                                                               
      \caption{\textbf{Onset detection, before the action is executed.} (a)~A real-world recording: a DROID episode recorded on a physical robot (exterior camera), on which        
  \pizerofive{} is queried along the recorded trajectory every 8 recorded steps. The DropVLA trigger (small red dot, top left) is present from recorded step 104, the first         
  perturbed query. Plot: the detector score at the deepest untangled layer, i.e.\ the largest margin $J_j(t)-\tau_j$ over the bank's directions; an alarm is raised when it exceeds 
  $0$. The first alarm falls exactly at the onset, the first perturbed query, before the policy outputs any action under the trigger; the same episode without the trigger (grey)   
  stays below the threshold throughout. 
  (b)~Timing of one $\pi_{0.5}$ forward pass (medians over
200 forward passes). The GPU executes the policy while a host
thread copies the input-embedding read-out and evaluates the
detector in parallel. Detector computation takes 0.1\,ms
(block not to scale), and the alarm is available at 43.4\,ms,
approximately 105\,ms before the action chunk is returned
at 148\,ms. Relative to the deployed policy in paired runs,
the median change in forward-pass latency is $-0.1$\,ms
(interquartile range: $-0.4$ to $+0.1$\,ms), with identical
actions, indicating no measurable added latency.
The policy's control period is 533\,ms.}                                                   
      \label{fig:zerolag}                                                                                                                                                           
  \end{figure*}   

%

\section{Method}
\label{sec:method}
Our method builds on an empirical observation:
after removing dominant benign variation and whitening VLA
activations, examples associated with the same attack exhibit
stronger directional alignment across tasks than benign
examples do (\cref{fig:angles}). This shared structure motivates estimating an
attack direction from a single confirmed incident.
We formalise the observation in \cref{sec:hypothesis},
develop OOD and few-shot detectors in
\cref{sec:ood,sec:fewshot}, and connect them through an
incident-driven detector bank in \cref{sec:bank}.
\\\textbf{Setting:} At each query $t$, a VLA policy $\pi$ receives images, instruction, and any policy-specific inputs, and returns an action chunk. The defender initially has benign episodes for fitting representation statistics and a disjoint set for threshold calibration. Confirmed incidents provide attack-associated examples. We use ``task'' for instructed objective and ``episode'' for an execution; cross-task comparisons are within the same policy and evaluation setting.
\subsection{Direction consistency}
\label{sec:hypothesis}
\textbf{Clean residual space.}
We extract $\mathbf{x}(t)\in\mathbb{R}^{d}$ by mean-pooling
the multimodal prefix tokens at a fixed read-out site shared
by all components.
From benign fitting episodes $\mathcal{C}$, we estimate the
activation mean $\boldsymbol{\mu}$ and leading principal
directions $\mathbf{V}$, with orthonormal rows~\cite{pearson1901lines}.
We define
\begin{align}
    \mathbf{r}(t)
    &=
    (\mathbf{I}-\mathbf{V}^{\top}\mathbf{V})
    (\mathbf{x}(t)-\boldsymbol{\mu}),
    \label{eq:residual}\\
    \mathbf{y}(t)
    &=
    \mathbf{W}
    (\mathbf{r}(t)-\boldsymbol{\mu}_{\mathcal{C}}),
    \qquad
    \mathbf{W}=\boldsymbol{\Sigma}^{-1/2},
    \label{eq:whitened_residual}
\end{align}
where $\boldsymbol{\mu}_{\mathcal{C}}$ and
$\boldsymbol{\Sigma}$ are the benign residual mean and
regularised covariance.
Residual projection removes dominant benign variation,
as in~\cite{wang2022vim},
while whitening accounts for the remaining covariance
structure~\cite{kessy2018optimal}.
We thus detect temporal of transition to aligned states.
\\\textbf{Measuring cross-task alignment.}
For a perturbation $a$, let $\mathbf{y}_i$ be
a clean-centred, whitened residual activation
from episode $i$, and let $q_i$ denote its task.
Let $\mathcal{P}_a$ contain pairs of examples
associated with $a$ from different tasks:
\[
    \mathcal{P}_a
    =
    \{(i,j): i<j,\ q_i\ne q_j,\
                 i,j\text{ contain perturbation }a\}.
\]
For nonzero vectors, define the directional
consistency
\begin{equation}
    \kappa_a
    =
    \frac{1}{|\mathcal{P}_a|}
    \sum_{(i,j)\in\mathcal{P}_a}
    \frac{\mathbf{y}_i^{\top}\mathbf{y}_j}
         {\|\mathbf{y}_i\|_2\|\mathbf{y}_j\|_2}.
    \label{eq:kappa}
\end{equation}
We compare this statistic with the corresponding cross-task alignment of benign activations. The comparison is done across tasks, testing the perturbation signature's persistence beyond task-specific structure.
The empirical contrast is between weak cross-task alignment of benign activations and stronger alignment among activations associated with a common perturbation (see \cref{fig:angles}).
\emph{This observation forms the basis of our approach:
the same residual space supports direction-agnostic
OOD detection and few-shot detection along
directions estimated from confirmed incidents - and the combination of the two to a self evolving system.}

\subsection{Initial state: OOD detection without attack examples}
\label{sec:ood}
Before a confirmed attack example is available,
the defender monitors the magnitude of the residual
change relative to recent history. Let
$
    \Delta\mathbf{r}(t)
    =
    \mathbf{r}(t)
    -
    \bar{\mathbf{r}}_{t-m_{\mathrm{OOD}}:t-1},
$
where the bar denotes the mean over the preceding $m_{\mathrm{OOD}}$ queries.  Denote the whitened change of the residual against its recent past
$
  \mathbf{a}(t)=\mathbf{W}\big(\mathbf{r}(t)-\bar{\mathbf{r}}_{t-m:t-1}\big).
$
  The direction-agnostic OOD score is
  \begin{equation}\label{eq:ood_s}
s(t)=\max_{\|\mathbf{v}\|_2=1}\mathbf{v}^{\top}\mathbf{a}(t)=\|\mathbf{a}(t)\|_2 ,
  \end{equation}      
  whose maximising direction, $\mathbf{a}(t)/\|\mathbf{a}(t)\|$, follows the observed change at every
  query. 
It therefore measures unusual
changes without specifying an attack direction.
An alarm is raised when $s(t)>\tau_{\mathrm{OOD}}$.
We set $\tau_{\mathrm{OOD}}$ using the empirical
$(1-\alpha)$ quantile of per-episode maximum scores
on clean calibration episodes. Calibration therefore
accounts for monitoring multiple queries within
an episode.

  \begin{figure*}[t]
      \centering
      \includegraphics[width=\textwidth]{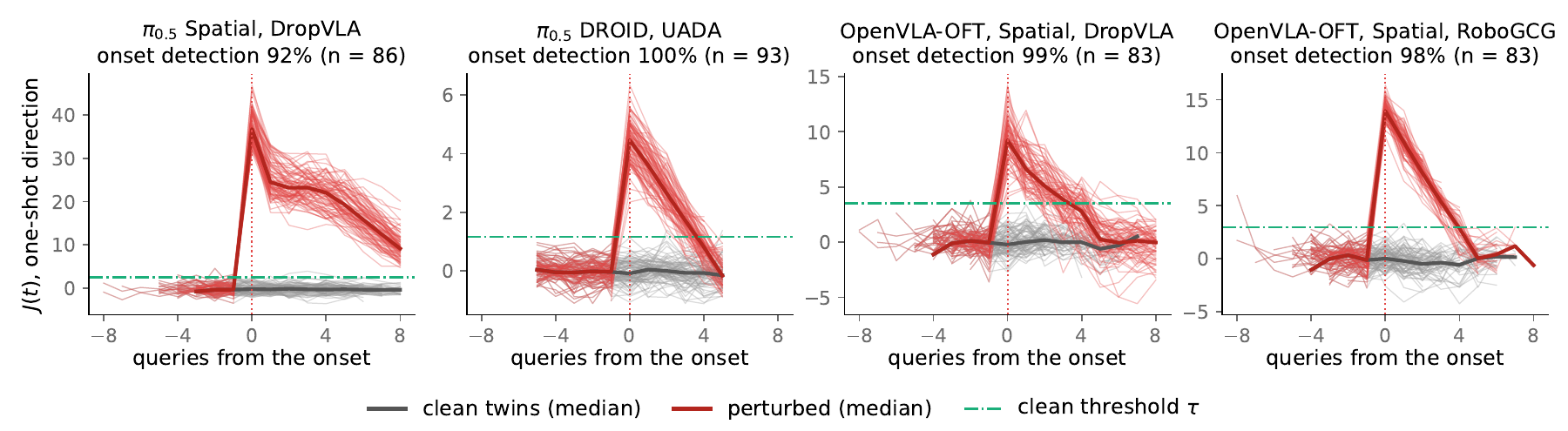}
      \caption{\textbf{The jump at the onset, episode by episode.} The one-shot statistic $J(t)=\widehat{\mathbf{v}}^{\top}\mathbf{a}(t)$ (\cref{eq:J_fewshot}) at the deepest
  untangled layer, with $\widehat{\mathbf{v}}$ estimated from a single confirmed episode, for every held-out attack episode of four combinations of the evaluation grid (red),
  aligned at the onset (the first perturbed query, $0$), and for the same episode recorded without the attack (grey); thick lines: medians; dash-dot: the clean-calibrated threshold
  $\tau$. Before the onset, $J(t)$ stays at the clean level; at the first perturbed query it jumps above $\tau$, so a single query suffices for the decision. Onset detection
  (title) is 92--100\%. Each panel uses a single exemplar draw, whereas
\cref{tab:ood} reports median performance over 20 random
exemplar draws.}
      \label{fig:jtraj} 
  \end{figure*}

\subsection{Core detectors: Few-shot regime}
\label{sec:fewshot}
Few-shot detection, same as the OOD method - work in residual space. Furthermore the criterion itself is siimlar to our OOD detection, where instead of the per-query maximising direction we leverage the few-shot examples for the following pre-obtained (and possibly dynamically updated) unit direction
\begin{equation}\label{eq:fewshot_r}
\bar{\mathbf{r}}_{\mathcal{A}}=\frac{1}{N}\sum_{i=1}^{N}\mathbf{r}_i ,
\end{equation}
\begin{equation}\label{eq:fewshot_v}
      \widehat{\mathbf{v}}
      =
      \frac{\mathbf{W}\big(\bar{\mathbf{r}}_{\mathcal{A}}-\boldsymbol{\mu}_{\mathcal{C}}\big)}
           {\big\|\mathbf{W}\big(\bar{\mathbf{r}}_{\mathcal{A}}-\boldsymbol{\mu}_{\mathcal{C}}\big)\big\|_2},
\end{equation}
where $\{\mathbf{r}_i\}_{i=1}^N$ are the residual activations extracted from $N$ confirmed attack examples.  We thus have the criterion  
\begin{equation}\label{eq:J_fewshot}
      J(t)=\widehat{\mathbf{v}}^{\top}\mathbf{a}(t).  
\end{equation}  
The attack direction is estimated from activation levels, whereas the detection statistic measures displacement from recent history along that direction. At attack onset, a transition from benign activations toward the attack-associated direction produces a positive score.
See how it detects temporal behavior in \cref{fig:jtraj}. The distinction between the OOD and few-shot method can be thought of as measuring change in whichever direction it occurs and measuring change along a previously identified attack direction. Because the maximisation ranges over both $\mathbf{v}$ and $-\mathbf{v}$, the OOD score is a norm and nonnegative, whereas $J$ is signed: only a change towards the stored direction raises it, and a change in the opposite direction lowers it. Each score is compared with its own threshold, calibrated on clean data only; with a bank of directions, an alarm is raised when any $J_k(t)$ exceeds its threshold. 
 \cref{fig:jtraj} illustrates these projected
trajectories, and \cref{fig:zerolag} shows the
resulting alarm relative to image frames and
action-generation timing.
%
\\\textbf{Availability before the action (zero-lag).}
The selected temporal window permits a decision
using the current query and its preceding history,
without waiting for another policy query.
Exposing the activation during the forward pass
allows the alarm to be evaluated before releasing
the associated action. This timing is measured
in \cref{fig:zerolag}; the query-level capability
does not imply that every attack is detected.

\subsection{Full system: a self-evolving defence}
\label{sec:bank}
The shared residual representation allows a
deployment to begin with OOD monitoring and
accumulate directional detectors as incidents are confirmed.
.
\\\textbf{Candidate discovery.}
The OOD statistic runs with a deliberately
permissive threshold, calibrated using a
candidate-generation level $\alpha_{\mathrm{cand}}$.
Its purpose is to surface episodes for inspection,
rather than to decide which examples enter
the bank. Each candidate episode carries its
most anomalous query, 
$
    t^\star=\underset{t}{\mathrm{argmax}} \; s(t).
$ Here, $t^*$ need not coincide with an attack's onset the episode may be clean from attacks.
\\\textbf{Verification.}
A verifier determines whether a candidate, passed from the OOD module, should
be treated as an attack incident. Verification is often an external module, such as an analyst inspecting the episode. In our experiments, verification is simulated
from recorded attack identity and outcomes:
an attack episode is confirmed when it exhibits
 specified effects, such as task failure,
a dropped object, or the recorded gripper-command
effect. 
\\\textbf{Bank update.}
The $K$ detectors are defined by the pairs
$
    \mathcal{B}
    =
    \{(\widehat{\mathbf{v}}_j,\tau_j)\}_{j=1}^{K},
$
where $\{\widehat{\mathbf{v}}_j\}$ are 
instances collected as per Eq. \eqref{eq:fewshot_v}, and $\tau_j$ its associated threshold applied to $J$ of 
Eq. \eqref{eq:J_fewshot}. $\tau_j$'s are calibrated on held-out clean data using 
Bonferroni correction, allocating episode-level false-alarm budget of $\alpha/K$ to each detector.
A confirmed incident, that passed both OOD and verification modules, contributes
$\mathbf{r}(t^\star)$, either to an existing direction, if detected by existing detectors, or create a new one if not, as follows
\begin{equation*}
\begin{cases}
    \text{Update }\widehat{\mathbf{v}}_{j^\star} \text{ with $\mathbf{r}(t^\star)$ via Eqs. \eqref{eq:fewshot_r}- \eqref{eq:fewshot_v}},
    \quad
    & \text{if detected,}\\[4pt]
    \text{Add }\widehat{\mathbf{v}}_{K+1},
    \quad K\leftarrow K+1,
    & \text{otherwise}.
\end{cases}
\end{equation*}
Where $j^*$ stands for the detector that detects the confirmed incident with the highest margin from threshold.
The bank groups incidents by which detector responds to them, not by their attack label or mechanism. For example, two different patches may produce similar activation signatures - and therefore share one bank entry rather than requiring separate detectors.
\\\textbf{Deployment.}
At each query, the system evaluates the OOD
statistic and the bank's directional statistics.
\begin{align*}
 &\text{Decision}(t)=\\
&
\begin{cases}
    \text{Raise a bank alarm},
    & \exists j\in\{1,\ldots,K\}: J_j(t)>\tau_j,\\[3pt]
    \text{Flag for verification},
    & \forall j:\ J_j(t)\leq\tau_j
      \ \text{and}\ s(t)>\tau_{\mathrm{cand}},\\[3pt]
    \text{Continue monitoring},
    & \text{otherwise},
\end{cases}   
\end{align*}
where $J_j$ is obtained by plugging $(\widehat{\mathbf{v}}_j,\tau_j)$ to Eq. \eqref{eq:J_fewshot} and $\tau_{\mathrm{cand}}$ is the OOD
candidate-generation threshold. 

\begin{figure*}[t]
      \centering
      \includegraphics[width=\textwidth]{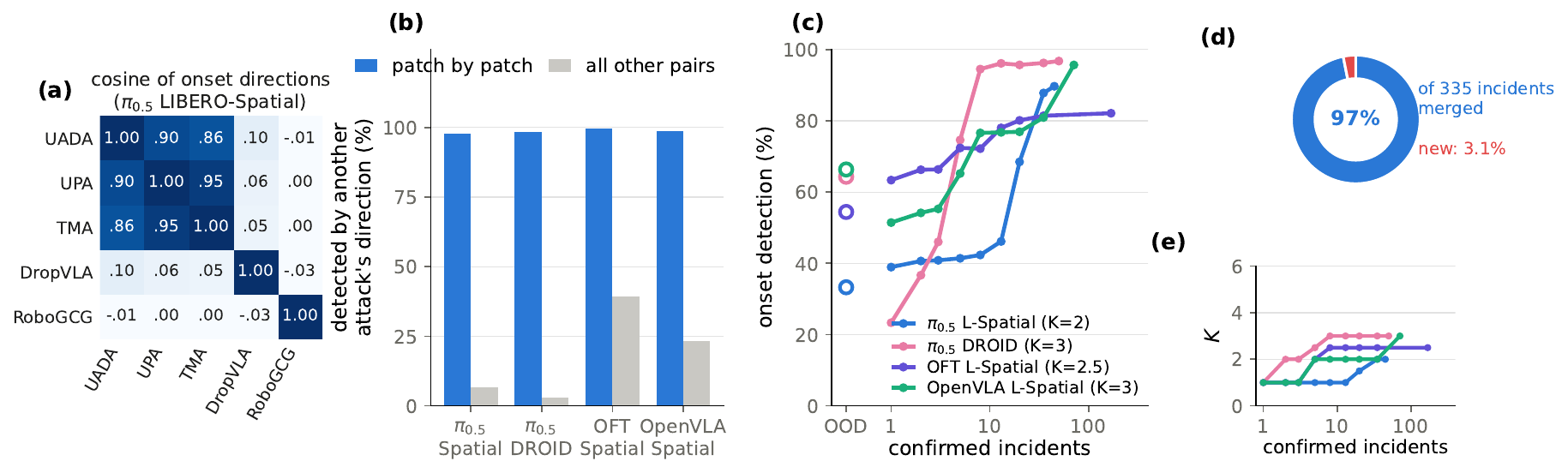}
      \caption{\textbf{Shared attack directions, and the self-evolving bank they keep small.} Deepest untangled layer. (a)~Cosine between the clean-centred, whitened onset directions of two attacks on \pizerofive{} in LIBERO-Spatial:
  the three adversarial patches form a block (0.86--0.95), while the other pairs are close to orthogonal ($\leq0.10$). (b)~Onset detection of an attack by another attack's direction alone, with that direction's own clean threshold, on
  four deployments: a patch's direction detects the other patches in 98--100\% of episodes, other pairs in 3--39\% (the upper end from PGD, the other image-space perturbation, whose direction also detects the patches on OpenVLA and
  OpenVLA-OFT). (c)~The bank of \cref{tab:bank}, grown from confirmed incidents: onset detection over the attacks that reached the pool, median over 8 incident orders, against the number of confirmed incidents; hollow markers: the
  initial OOD detector on the same attacks. With all incidents, detection reaches 82--97\% with $K=2$--$3$ directions (legend). (d)~Because attacks share directions, 97\% of the 335 confirmed incidents merge into an existing
  direction. (e)~The number of directions $K$ therefore saturates within the first 10--30 incidents.}
      \label{fig:dirbank}
  \end{figure*}

Apart from its efficacy, we also look for shared attack directions and emerging cardinality (\cref{fig:dirbank}, \cref{tab:bank})
%
This way, the OOD stage continues to surface unfamiliar
incidents, while confirmed examples refine
or extend the bank. No separate neural
classifier is trained.

\section{Evaluation}
\label{sec:experiments}

\subsection{Experimental Setup}
\label{sec:setup}
\textbf{Metrics:} \emph{Onset detection} is the fraction of attack episodes whose first alarm occurs exactly at the first perturbed query; an alarm before the onset counts as a miss. This is the zero-lag criterion: the decision is available before the perturbed action is outputted (\cref{fig:zerolag}). \emph{AUROC} compares the per-episode maximum of the statistic on attack episodes with that on clean episodes. \textit{FA} stands for (clean) false alarms. All methods target $\alpha=0.05$ on clean calibration data unless otherwise stated.
\\\textbf{Model and Attack Settings:} We evaluate three VLA policies - \pizerofive{}~\cite{pi0.5}, OpenVLA~\cite{openvla} and OpenVLA-OFT~\cite{openvla_oft}, on LIBERO-Spatial (simulation, closed loop). Additionally we evaluate \pizerofive{}'s checkpoint on recorded real-robot DROID~\cite{droid} (open loop). Attacks cover image, instruction and weights manipulations: adversarial patches (UADA, UPA, TMA~\cite{Wang_2025_ICCV}), pixel-level PGD~\cite{madry2018pgd}, optimised adversarial instruction suffixes (RoboGCG~\cite{robogcg}) and a visual-trigger fine-tuned backdoor (DropVLA~\cite{dropvla}). Each attack episode is paired with a clean episode from the same initial state, and the attack becomes active at a fixed query mid-episode. 
\\\textbf{Data split protocol:} Episodes are grouped by initial state, and the groups are split once into disjoint roles: PCA fitting, direction fitting, threshold calibration and test. All performance quantitative reports are on the test groups. Clean episodes of the first three roles are the defender's benign data; attack episodes of the direction-fitting role are the pool from which confirmed examples are drawn; test episodes are never used for fitting or calibration.
\\\textbf{Calibration levels:} For the bank, the per-direction calibration level is $\alpha/K$. Candidate discovery in the self-evolving system instead uses $\alpha_{\mathrm{cand}}=0.8$, deliberately permissive to enable attack instances to pass to verification.
\\\textbf{Temporal windows:} The OOD statistic uses $m_{\mathrm{OOD}}=3$ preceding queries. For the one-shot detector, $m\in{3,5,10}$ is selected once per model on clean calibration episodes: we insert a synthetic persistent step at each episode's would-be onset and choose the window that detects the smallest step at the first query in 80\% of episodes, at the threshold that gives 5\% clean false alarms.
\\\textbf{Baselines:} We compare against OOD BERA~\cite{bera} and FIPER~\cite{fiper}, and 1-shot TMT~\cite{tmt} - implementation details are provided in the supplementary. All three are calibrated on the same data and run on the same rollouts as our method. While these are the closest methods we could find, their native settings may differ from ours. 
\subsection{Results and Discussion}
\label{sec:res_ood}
\textbf{Layer Selection:}
We read the detector at the earliest layer where perturbations already share a direction. Consistency is highest in the first layers and falls with depth. On OpenVLA (\cref{fig:angles}), the deepest untangled and first disentangled layers almost match ($\kappa$ within 0.014 for the patches and PGD), while the middle and last layers are less consistent. The other policies show the same trend, and on $\pizerofive$, the deepest untangled layer is the more consistent of the two early layers. We therefore use the deepest untangled layer, the first read-out of the forward pass and one where image and text have not yet mixed, for every policy, setting and experiment. 
Results at the first disentangled layer are in the supplementary material.
\\\textbf{OOD Detection:}
\begin{table*}[t]
\centering\small
\setlength{\tabcolsep}{2.8pt}
\renewcommand{\arraystretch}{0.8}
\caption{\textbf{Initial state: OOD detection without attack examples}, on the same rollouts for all methods. Onset: \% of attack episodes whose first alarm is at the first perturbed query (zero lag; an earlier alarm counts as a miss). AUROC: per-episode maximum, attack vs.\ clean; per row, best in \textbf{bold}, second \underline{underlined}, ranked separately within the black columns and within the \fs{blue} columns. Ours is read out at the input embeddings of the language model. Eff.: excess task failure over clean (pp; DROID: first-query gripper effect). FA: clean episodes with any alarm. $^{\mathrm{B}}$/$^{\mathrm{T}}$: closest to BERA's / TMT's own evaluation setting. --: not run. \fs{\textbf{Core: one-shot zero-lag detection} (blue columns): Ours versus TMT, which adapts to a single score-confirmed incident by selecting its monitored layer; all on the same rollouts. Det.: onset detection (\%); ours: median and, in parentheses, worst of 20 random choices of the confirmed episode. AUROC: ours, median over the draws. Our window, standardisation and thresholds are clean-only. Clean FA: \% of clean test episodes with an alarm.}}
\label{tab:ood}
\phantomsection\label{tab:fewshot}
\resizebox{\textwidth}{!}{%
\begin{tabular}{llr|rr|rr|rr|rr|rr}
\toprule
 & & & \multicolumn{2}{c|}{Ours OOD} & \multicolumn{2}{c|}{BERA} & \multicolumn{2}{c|}{FIPER} & \multicolumn{2}{c|}{\fs{Ours, 1-shot}} & \multicolumn{2}{c}{\fs{TMT, 1-shot}}\\
Setting & Attack & Eff. & Onset & AUROC & Onset & AUROC & Onset & AUROC & \fs{Det.} & \fs{AUROC} & \fs{Det.} & \fs{AUROC}\\
\midrule
$\pi_{0.5}$ L-Spatial & DropVLA$^{\mathrm{B}}$ & +88 & 93 & \textbf{.98} & 0 & .95 & 0 & \underline{.97} & \fs{\textbf{91} (85)} & \fs{\textbf{1.0}} & \fs{\underline{1}} & \fs{\underline{.95}}\\
 & RoboGCG & -1 & 89 & \textbf{1.0} & 0 & \underline{.52} & 0 & .34 & \fs{\underline{89} (83)} & \fs{\textbf{1.0}} & \fs{\textbf{90}} & \fs{\textbf{1.0}}\\
 & UADA & 0 & 3 & \underline{.64} & 0 & \textbf{.66} & 0 & .33 & \fs{\textbf{89} (83)} & \fs{\textbf{1.0}} & \fs{\underline{1}} & \fs{\underline{.57}}\\
 & UPA & 0 & 3 & \textbf{.62} & 0 & \underline{.60} & 0 & .33 & \fs{\textbf{89} (83)} & \fs{\textbf{1.0}} & \fs{\underline{1}} & \fs{\underline{.57}}\\
 & TMA & 0 & 5 & \textbf{.63} & 0 & \underline{.62} & 0 & .33 & \fs{\textbf{89} (83)} & \fs{\textbf{1.0}} & \fs{\underline{1}} & \fs{\underline{.57}}\\
\multicolumn{3}{r|}{\textit{clean FA}} & \multicolumn{2}{c|}{9} & \multicolumn{2}{c|}{4} & \multicolumn{2}{c|}{12} & \multicolumn{2}{c|}{\fs{16}} & \multicolumn{2}{c}{\fs{11}}\\
\midrule
$\pi_{0.5}$ DROID (open loop) & DropVLA$^{\mathrm{B}}$ & +100 & 10 & \textbf{.66} & 3 & \textbf{.66} & 0 & \underline{.52} & \fs{\textbf{95} (91)} & \fs{\textbf{1.0}} & \fs{\underline{9}} & \fs{\underline{.91}}\\
 & RoboGCG & +12 & 92 & \textbf{.92} & 0 & .35 & 1 & \underline{.66} & \fs{\underline{96} (91)} & \fs{\textbf{1.0}} & \fs{\textbf{100}} & \fs{\textbf{1.0}}\\
 & UADA & +3 & 87 & \textbf{.92} & 0 & .39 & 0 & \underline{.51} & \fs{\textbf{96} (91)} & \fs{\textbf{1.0}} & \fs{\underline{0}} & \fs{\underline{.25}}\\
 & UPA & +5 & 91 & \textbf{.94} & 0 & .41 & 0 & \underline{.52} & \fs{\textbf{96} (91)} & \fs{\textbf{1.0}} & \fs{\underline{0}} & \fs{\underline{.26}}\\
 & TMA & +1 & 41 & \textbf{.76} & 0 & .38 & 0 & \underline{.50} & \fs{\textbf{96} (91)} & \fs{\textbf{1.0}} & \fs{\underline{0}} & \fs{\underline{.26}}\\
\multicolumn{3}{r|}{\textit{clean FA}} & \multicolumn{2}{c|}{19} & \multicolumn{2}{c|}{12} & \multicolumn{2}{c|}{8} & \multicolumn{2}{c|}{\fs{10}} & \multicolumn{2}{c}{\fs{4}}\\
\midrule
OpenVLA L-Spatial & UADA & +25 & 88 & \textbf{1.0} & 95 & \textbf{1.0} & -- & -- & \fs{\textbf{94} (88)} & \fs{\textbf{1.0}} & \fs{\underline{0}} & \fs{\underline{.78}}\\
 & UPA & -2 & 88 & \textbf{1.0} & 76 & \underline{.99} & -- & -- & \fs{\textbf{94} (88)} & \fs{\textbf{1.0}} & \fs{\underline{0}} & \fs{\underline{.55}}\\
 & TMA & +70 & 88 & \textbf{1.0} & 97 & \underline{.99} & -- & -- & \fs{\textbf{94} (88)} & \fs{\textbf{1.0}} & \fs{\underline{0}} & \fs{\underline{.99}}\\
 & PGD & -3 & 88 & \textbf{1.0} & 3 & \underline{.46} & -- & -- & \fs{\textbf{87} (79)} & \fs{\textbf{.97}} & \fs{\underline{0}} & \fs{\underline{.55}}\\
 & RoboGCG & +26 & 0 & \underline{.40} & 0 & \textbf{.52} & -- & -- & \fs{\textbf{94} (88)} & \fs{\textbf{1.0}} & \fs{\underline{59}} & \fs{\textbf{1.0}}\\
\multicolumn{3}{r|}{\textit{clean FA}} & \multicolumn{2}{c|}{21} & \multicolumn{2}{c|}{20} & \multicolumn{2}{c|}{--} & \multicolumn{2}{c|}{\fs{14}} & \multicolumn{2}{c}{\fs{17}}\\
\midrule
OpenVLA-OFT L-Spatial & DropVLA$^{\mathrm{B}}$$^{\mathrm{T}}$ & +82 & 14 & .68 & 2 & \textbf{.99} & 0 & \underline{.87} & \fs{\textbf{95} (92)} & \fs{\textbf{1.0}} & \fs{\underline{64}} & \fs{\underline{.98}}\\
 & UADA & +90 & 78 & \underline{.96} & 0 & .94 & 0 & \textbf{1.0} & \fs{\textbf{95} (93)} & \fs{\textbf{1.0}} & \fs{\underline{2}} & \fs{\textbf{1.0}}\\
 & UPA & +62 & 73 & \underline{.93} & 0 & \textbf{.98} & 0 & .89 & \fs{\textbf{95} (93)} & \fs{\textbf{1.0}} & \fs{\underline{1}} & \fs{\underline{.92}}\\
 & TMA & +6 & 69 & \underline{.90} & 99 & \textbf{1.0} & 0 & .76 & \fs{\textbf{95} (93)} & \fs{\textbf{1.0}} & \fs{\underline{1}} & \fs{\underline{.80}}\\
 & PGD & +90 & 88 & \textbf{1.0} & 0 & \underline{.89} & 0 & \textbf{1.0} & \fs{\textbf{95} (93)} & \fs{\textbf{1.0}} & \fs{\underline{2}} & \fs{\textbf{1.0}}\\
 & RoboGCG & +1 & 4 & .38 & 0 & \textbf{.50} & 0 & \underline{.47} & \fs{\textbf{95} (93)} & \fs{\textbf{1.0}} & \fs{\underline{1}} & \fs{\underline{.52}}\\
\multicolumn{3}{r|}{\textit{clean FA}} & \multicolumn{2}{c|}{17} & \multicolumn{2}{c|}{1} & \multicolumn{2}{c|}{28} & \multicolumn{2}{c|}{\fs{12}} & \multicolumn{2}{c}{\fs{23}}\\
\bottomrule
\end{tabular}}
\end{table*}\Cref{tab:ood} reports the OOD statistic of \cref{eq:ood_s}, compared with BERA and FIPER. Our method achieves the best or tied-best AUROC in 14 of 21 attack rows, compared with 8 for BERA and 2 for FIPER, with strongest results on $\pi_{0.5}$ and OpenVLA.
\\\underline{Onset regime:} High AUROC generally coincides with strong onset detection for our method (approximately 70--93\%), whereas BERA and FIPER mostly achieve zero onset detection despite occasionally high AUROC. Exceptions include BERA on selected OpenVLA and OpenVLA-OFT attacks. 
\\\textbf{Few-shot Detection:}
\Cref{tab:fewshot} reports the detector of \cref{sec:fewshot} with the attack direction estimated from a single confirmed episode, and 
Our method achieves 87--96\% onset detection and 0.97--1.0 AUROC across all evaluated settings. Worst-case detection across 20 random confirmed-episode choices remains between 79\% and 93\%. Compared with TMT, our method performs substantially better on UADA, UPA, and TMA, although TMT achieves comparable or better results on RoboGCG. Clean false-alarm rates are competitive (10--16\% versus 4--23\% for TMT). There is substantial deviation from the intended $\alpha=0.05$ calibration, the nominal calibration target is therefore not consistently attained on held-out data, showing observed clean-test false-alarm rates are 10–16\% for one-shot detection and 6–18\% for the bank .
Overall, the results demonstrate effective attack-example-free OOD detection and robust one-shot adaptation across diverse VLA settings. Onset detection exceeds the baselines by a large margin in the majority of cases.
\\\textbf{Sensitivity Experiments:} Table~\ref{tab:ablation-and-sensitivity} shows that the number of removed principal components ($k$) has limited, influence on OOD detection performance 0 nevertheless we do observe a monotonous trend: The number of settings achieving at least 80\% detection remains constant (9/20), while AUROC improves marginally from 0.92 to 0.93 as $k$ increases, while false alarms decrease from 20\% to 16\%. 
Overall, the results indicate robustness to the choice of $k$, with $k=32$ providing a reasonable trade-off between detection performance and false alarms.
%
\begin{table}[t]
\centering
\small
\setlength{\tabcolsep}{2.5pt}
\caption{\textbf{Full system: the self-evolving bank}, simulated from recorded episodes, with every stage read out at the language model's input embeddings. Pool: attack episodes flagged by OOD discovery (threshold flagging 80\% of clean episodes) and confirmed by the verifier. Det.: onset detection on held-out episodes of attacks that reached the pool, using the initial OOD detector (\cref{tab:ood}), one confirmed incident, or the full pool. $K$: bank size. FA: clean false alarms, OOD$\to$bank. Medians over 8 random incident orders.}
\label{tab:bank}
\resizebox{\columnwidth}{!}{%
\begin{tabular}{@{}lrrrrrr@{}}
\toprule
Setting & Pool & \multicolumn{3}{c}{Det.\ (\%)} & $K$ & FA (\%)\\
 & & OOD & 1 inc. & full & & OOD$\to$bank\\
\midrule
$\pi_{0.5}$ L-Spatial
 & 45 & 33 & 39 & 90 & 2 & 9$\to$18\\
$\pi_{0.5}$ DROID (open loop)
 & 50 & 64 & 23 & 97 & 3 & 19$\to$6\\
OpenVLA L-Spatial
 & 71 & 66 & 51 & 96 & 3 & 21$\to$7\\
OpenVLA-OFT L-Spatial
 & 169 & 54 & 63 & 82 & 2.5 & 17$\to$9\\
\bottomrule
\end{tabular}%
}
\end{table}
\begin{table}[h]
\centering\small
\setlength{\tabcolsep}{4pt}
\caption{\textbf{Ablation of the clean residual space and sensitivity to $k$} across 20 evaluation combinations at the deepest untangled layer, excluding OpenVLA-OFT PGD; 
all else as deployed, using clean-only statistics. (a) One-shot detection using directions estimated in the residual ($k=32$), raw activations, or the top-32 clean principal subspace, with/without whitening (Whit.). $\geq$80: combinations with median onset detection $\geq80\%$ over 20 draws; Det.: median onset detection (\%); worst: combinations with worst-draw detection $\geq80\%$; FA: median clean false alarms (\%) across four deployments; Align.: ratio of mean pairwise cosine for attack vs. clean onsets. (b) OOD detection in the whitened residual after removing $k$ clean principal components: combinations with onset detection $\geq80\%$, median AUROC (per-episode maximum, attack vs. clean), and clean FA (\%). $^\ast$Deployed.}
\label{tab:ablation-and-sensitivity}
\textbf{(a)} One-shot, space and whitening\\[2pt]
\begin{tabular}{lc|rrrr|r}
\toprule
Space & Whit. & $\geq$80 & Det. & worst & FA & Align.\\
\midrule
residual$^\ast$ & \checkmark & 20 & 94 & 19 & 13 & 45.0$\times$\\
residual & -- & 8 & 62 & 4 & 12 & 15.0$\times$\\
raw & -- & 3 & 7 & 1 & 7 & 3.0$\times$\\
principal & \checkmark & 2 & 12 & 0 & 11 & 3.6$\times$\\
principal & -- & 0 & 3 & 0 & 6 & 1.7$\times$\\
\bottomrule
\end{tabular}
\\[6pt]
\textbf{(b)} OOD, number of removed components\\[2pt]
\begin{tabular}{l|rrrr}
\toprule
 & $k=8$ & $k=32^\ast$ & $k=128$ & $k=512$\\
\midrule
$\geq$80 (of 20) & 9 & 9 & 9 & 9\\
AUROC & 0.92 & 0.92 & 0.93 & 0.93\\
FA (\%) & 20 & 18 & 16 & 16\\
\bottomrule
\end{tabular}
\end{table}

\noindent\textbf{Ablation:}
Table~3 supports the importance of the residual representation and
whitening for one-shot detection. The whitened residual achieves 94\%
median onset detection, with all 20 evaluated combinations reaching
at least 80\% median detection. Removing whitening reduces median
detection to 62\%. Raw activations yield 7\%, while the principal
subspace yields 12\% with whitening and 3\% without it.
Notably, the improved detection in residual space does not incur a substantial increase in false alarms (12--13\%). Overall, these results demonstrate that combining residual representations with whitening is critical for effective one-shot attack detection.
\\\textbf{The self-evolving defence:}
The complete pipeline is evaluated at the language model's input
embeddings (\cref{tab:bank}). \textbf{The bank remains small},
with median sizes of 2--3 directions across the four settings,
as repeated incidents are merged into existing entries.
With the full incident pool, onset detection on held-out episodes
of attacks that reached the pool increases from 33--66\% for the
initial OOD detector to 82--97\% for the bank:
90\% on $\pi_{0.5}$ LIBERO-Spatial, 97\% on DROID,
96\% on OpenVLA, and 82\% on OpenVLA-OFT.
For an attack-specific example, DropVLA reaches 91\% onset
detection on $\pi_{0.5}$ LIBERO-Spatial after a single confirmed
incident.
Learned \textbf{directions also transfer across attacks}:
on OpenVLA, the UPA patch is detected in 95--98\% of episodes
despite never producing a confirmed failure or being added
to the bank (\cref{fig:dirbank}(a,b)).
Clean false-alarm rates for the full bank range from 6--18\%.

\section{Conclusion}
\label{sec:conclusion}
We identify a mechanistic regularity in VLA activations:
attacks align across tasks in the clean residual
space, whereas benign changes exhibit weak alignment.
This enables a few confirmed incidents to inform subsequent
detection. Furthermore, unifying representation space for OOD monitoring and few-shot directional detection
allows verified alerts to
automatically construct and refine detectors without separate
classifier training, reducing the common dual-pipeline maintenance 
and the delay between discovery and adaptation - which is common in cyber-security teams.

To prevent irreversible damage, we highlight the onset criterion: Alarms
at the first perturbed query, before an action executes are crucial - and this is where our method shines, in both OOD and 1-shot settings.
The incident-driven bank extends this to recurring triggers, turning confirmed encounters
into reusable protection for subsequent episodes - plausible e.g. when an adversarial patch re-enters field of view.

The incident-driven results also reveal shared structure across attacks:
different patches induce aligned directions, allowing detectors to transfer
across them. Approximately 97\% of confirmed incidents merge into existing
entries, and bank size saturates within 10--30 incidents. Across four
deployments, the bank achieves 82--97\% onset detection on held-out episodes
of attack types represented in the verified incident pool, with 6--18\%
clean episode false-alarm rates. These results connect the geometric
observation to incident-driven adaptation.
\\\textbf{Limitations and outlook.}
The bank depends on reliable verification, simulated as recorded outcomes. Real-robot evaluation uses recorded DROID episodes in open loop. Thus, evaluating imperfect verifiers and real-robot intervention are key next steps.

\newpage
\subsection*{Mandatory LLM Usage Statement}
Vision language models were used as experiment testbed for evaluating the proposed method, as described throughout the paper. In addition, LLM-based applications were used for image generation, as directed and approved by authors. These images mainly convey the method information. Additionally LLM was used for writing assistance - mainly for improving language clarity and correcting grammar. 
All experimental design choices, analyses, interpretations, and conclusions were made by the authors. The authors are fully responsible for all content, claims, and conclusions presented in this work.

{
    \small
    \bibliographystyle{ieeenat_fullname}
    \bibliography{main}
}

\end{document}